\documentclass[a4paper,conference]{IEEEtran}

\usepackage{tabularx}

\ifCLASSINFOpdf
   \usepackage[pdftex]{graphicx}
\else
   \usepackage[dvips]{graphicx}
\fi

\usepackage{amsmath}

\usepackage{algorithmic}

\usepackage{array}

\makeatletter
\def\ps@manuscript{%
  \def\@oddhead{}\def\@evenhead{}%
  \def\@oddfoot{\parbox[t]{\textwidth}{\normalfont\fontsize{7}{8}\selectfont
  Author accepted manuscript. ICPR 2022, pp.~713--719. DOI: 10.1109/ICPR56361.2022.9956704.\par
  \copyright{} 2022 IEEE. Personal use of this material is permitted. Permission from IEEE must be obtained for all other uses, in any current or future media, including reprinting/republishing this material for advertising or promotional purposes, creating new collective works, for resale or redistribution to servers or lists, or reuse of any copyrighted component of this work in other works.}}%
  \let\@evenfoot\@oddfoot}
\makeatother
\begin{document}
\title{Low-light Image Enhancement Using Chain-consistent Adversarial Networks}

\author{
\IEEEauthorblockN{Minghao Liu, Jiahao Luo, Xiaohan Zhang, Yang Liu, James Davis}
\IEEEauthorblockA{Computer Science and Engineering \\
University of California, Santa Cruz\\
Email: mliu40@ucsc.edu, jluo53@ucsc.edu, xzhang31@uvm.edu, yangliu@ucsc.edu, davis@cs.ucsc.edu
}
}

\maketitle
\thispagestyle{manuscript}

\begin{abstract}
The capability to generate clear and bright images in low light situations is crucial for photographers, engineers, and researchers.
When it is not possible to modify the imaging conditions, an algorithm to enhance images is needed. Traditional methods require manually adjusting parameters to tune the image. Supervised learning methods need to collect a large amount of paired data for training.
In this paper, we demonstrate an semi-supervised method for low light image enhancement, using a chain of cycle consistent generators.
We show the effectiveness of our method by comparing it to existing image enhancement methods,  both using standard image quality metrics and by using human perceptual judgements. We include an ablation study for features in our model. Our proposed method is computationally efficient and does not require paired training data.

\end{abstract}

\section{Introduction}
\label{intro}

Many images are underexposed when they are taken, resulting in dark images that are difficult for both humans and  machine vision applications to analyze. An algorithm that automatically enhances these images to proper exposure would enable or improve many applications.

If access to the camera is available, the most common approach is to modify the way that images are taken, either by extending shutter time or through coded imaging, to obtain more light. However these methods can result in image artifacts such as blur, and are not applicable for processing the billions of existing images which are too dark. A post processing method is needed.

Once the image is taken, it is possible to simply apply a contrast or gamma enhancement to increase the apparent brightness. For example, the ISO setting of a digital camera is essentially a gain applied to the raw pixel measurements. However, for dark images the noise level is close to the signal level, and simply boosting the signal can result in visible noise which also affects later vision algorithms. In addition, simply boosting gain to bring one part of an image into proper exposure often results in saturation of other parts of the image. A method which brings the entire image into proper exposure is desired.

Special purpose image enhancement methods have been proposed using supervised learning~\cite{wei_deep_2018}. These methods use paired low light and brighter ground truth images. Unfortunately the available datasets are small and often camera specific~\cite{chen_learning_2018}. Gathering additional paired data is difficult and limited to static scenes that can be imaged under several conditions.

This paper proposes using an semi-supervised learning approach with unpaired dark and light images. This alleviates the need to tediously construct special purpose paired training datasets with precisely matched light and dark images, since any images can be used. Our method applies a chain of cycle-consistent generators to the problem of low light image enhancement.

We evaluate our proposed model against existing methods of image enhancement~\cite{7782813,wei_deep_2018}, both by visual inspection and numerically using Structural Similarity~\cite{wang04}. We find that our method performs better than existing methods despite having access to only unpaired training data.

The contribution of this paper is a low light image enhancement method using a chain of cycle consistent generators. This method does not require ground truth image pairs, and produces state-of-the-art results.

\section{Related works}
\label{related_works}

\noindent
\textbf{Modifying the Imaging Process:} Properly exposed images can be obtained through modification of the imaging process. Simply increasing the exposure time results in more light, but also blurry images. A variety of deconvolution methods seek to remove this blur \cite{Fergus06,pan2016blind}. Alternately a sequence of short noisy exposures can be combined into a single properly exposed noise free image ~\cite{Tellen07,Hasinoff16,Liu2014}. If modification of the camera is possible, then changing the pixel array to receive more light can enhance exposure~\cite{Nara_enhancing,wang2011new}. None of these methods is applicable to our task of enhancing photos which have already been taken.

\noindent
\textbf{Denoising:} Image denoising has long been studied and surveys exist~\cite{motwani2004survey}. Traditional methods rely on filter banks to extract correlation among pixels in a small neighborhood \cite{710815,4271520,chatterjee2011patch}. Buades \textit{et al.} showed the relationship between global image information and denoising~\cite{buades2005non}. Deep learning based methods have also been applied  \cite{lefkimmiatis2018universal}\cite{zhang2017beyond}\cite{agostinelli2013adaptive}. These methods seek to reduce image noise, but do not seek to change subjective measures such as global or local image brightness to enhance the overall image.

\noindent
\textbf{Generative Adversarial Network:} Generative Adversarial Networks (GAN)~\cite{goodfellow2014generative} have generators for creating new content in a target domain and discriminators which estimate the divergence between the distribution of real samples and the distribution of generated samples. GANs usually do not need paired data for training. These domain adaption methods have been widely used in computer vision research, including image enhancement tasks such as super resolution~\cite{ledig2017photo} and dehazing~\cite{engin2018cycle}.  Chen et al. \cite{Chen:2018:DPE} proposes a two-way GAN which learns to produce enhanced images similar to user level photo retouching. However none of these work has addressed the task of low light image enhancement.

Extensions to GANs exist, most relevant to our work are CycleGANs~\cite{CycleGAN2017} which introduce a cycle consistent loss function. We generalize this concept to a \textit{chain} of cycle consistent stages.

\noindent
\textbf{Conventional methods for Low-Light Enhancement:}  Low-light Image Enhancement (LLIE) has been investigated for decades. The most intuitive way is amplifying the pixel value on the low-light image. However, this method usually comes with manually tuning the amplification ratio, and saturation. Adaptive Histogram Equalization (AHE) does not need to manually tune parameters, but it amplifies the noise in the original low-light image. To alleviate image noise, denoising methods can be applied as a post-process.
More recently, global illumination has been taken into account in LLIE. The Retinex model underlies many modern methods and describes human perception to color, decomposing images into two components, reflectance and illumination~\cite{land1977retinex}. For example, LIME is based on Retinex and finds the maximum intensity of each pixel across color channels and constructs an illumination map, then solves the refinement problem using Augmented Lagrangian Multiplier~\cite{7782813}.
These methods require hand crafted features or parameter tuning to generate enhanced images, and are thus difficult to deploy in real scenarios.

\noindent \textbf{Deep Learning methods for Low-Light Image Enhancement:} Most existing deep learning LLIE methods rely on supervised training which implies requiring a large amount of paired low light and bright light data~\cite{lore2017llnet}. Chen et al~\cite{chen_learning_2018} capture a sensor specific dataset, and replace much of the image processing pipeline with an image enhancer which works directly on camera raw images. Retinex theory has also been applied in deep learning based LLIE.  RetinexNet~\cite{wei_deep_2018} is a supervised method reconstructing enlightened images from disentangled illumination and reflectance. Unfortunately these supervised methods are designed for a specific training domain, and are not applicable to a new domain without capturing a domain dependant paired training set.

\section{Method}
\label{method}
\subsection{Overall architecture}

\begin{figure}[!htb]
    \centering
    \raisebox{0.2\height}{
    \includegraphics[scale = 0.25]{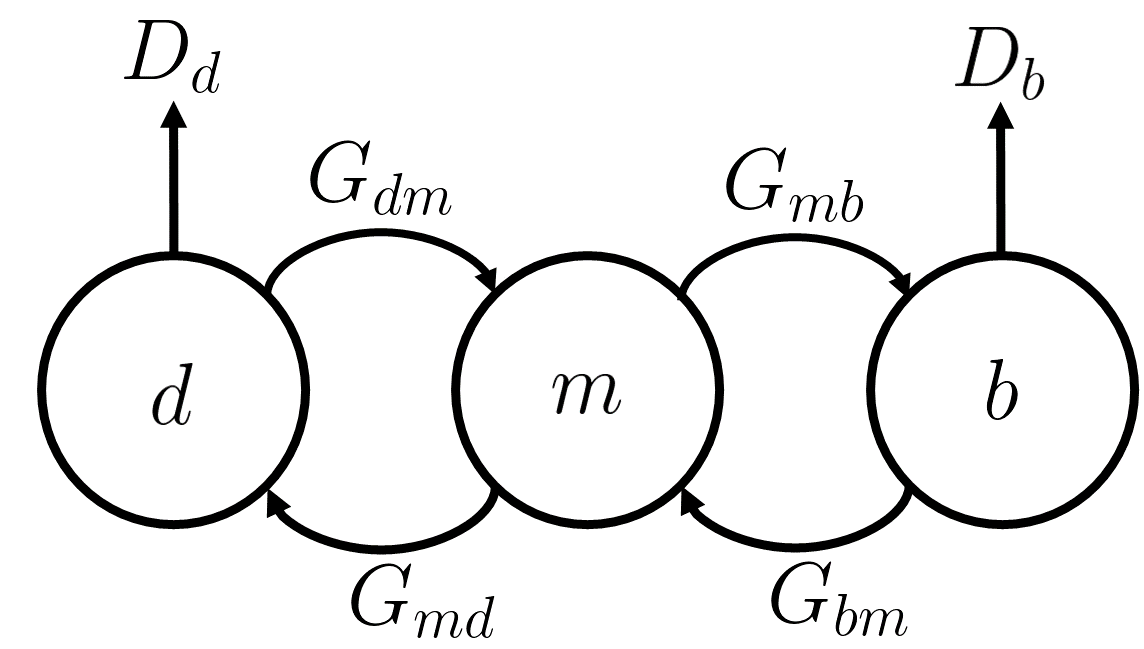}
    }
    \vspace{1em}
    \includegraphics[width=9cm]{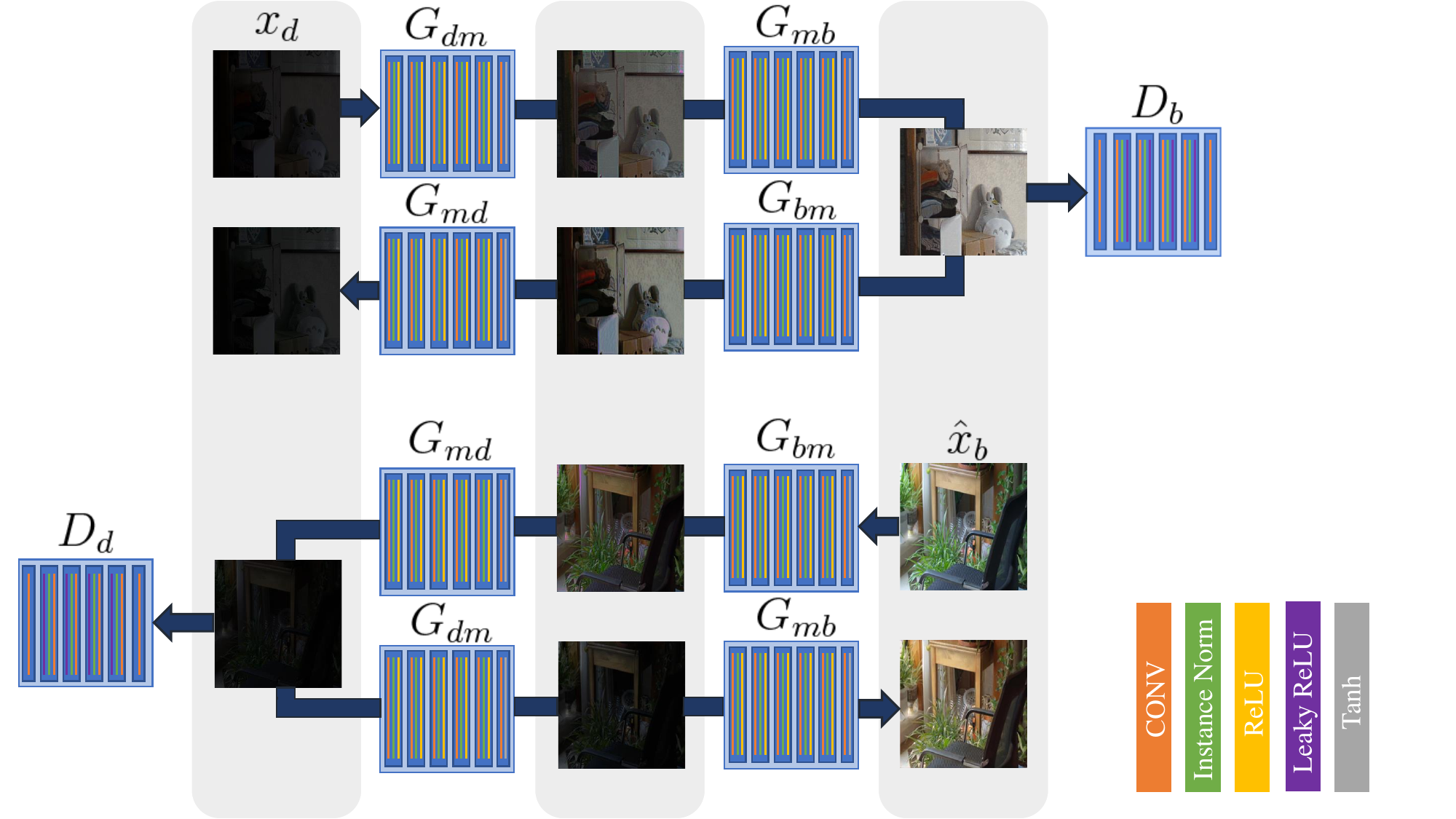}
    \caption{Overview of the ChainGAN model, consisting of a chain of cycle consistent generators. $G_*$ stand for generators which map a source domain to a target domain specified by the direction of the arrow. $D_*$ stand for discriminators.}

    \label{chain-GAN-overview}
\end{figure}

The primary contribution of this paper is state of the art results on low light image enhancement. To achieve this we use a chained generative model. To distinguish this from an architecture with a single cycle, we call this ChainGAN.

The model architecture is shown in Figure \ref{chain-GAN-overview}. We define three domains in our model: $d$ for low light dark images, $m$ for medium low light images and $b$ for bright normal light images. We acquire the input images, $x_d$ and $x_b$, for domain $d$ and $b$ from unpaired image datasets. Images in the $m$ domain exist only internally to our model. Four generators, $G_{dm}, G_{mb}, G_{bm},G_{md}$,  are used to link these three domains. For example, $G_{dm}$ maps from domain $d$ to $m$.  Two discriminators, $D_{d}$ and $D_{b}$, are used to distinguish the generated and true images in domain $d$ and $b$.

An important component in ChainGAN is the medium state. In our experiments, we observe that the model without a medium state suffers from generating blurry, noisy and inconsistent color images. The addition of a medium state reduces the domain gap and thus helps transfer from the low-light image to desired output.

\subsection{Loss Functions}
The ChainGAN architecture has additional components so requires new loss terms.  Generators are trained to minimize a weighted linear combination of all losses, while discriminators are trained to maximize only adversarial loss.

Terms include both those which exist in CycleGAN: Adversarial loss $(L_{adv_b}, L_{adv_d})$, Chain Reconstruction Loss ($L_{recon\_chain_{db}}$, $L_{recon\_chain_{bd}}$), Chain Identity Loss ($L_{iden\_chain_{db}}$, $L_{iden\_chain_{bd}}$), and terms which are newly introduced to support the middle stage of our architecture: Link Reconstruction Loss ($L_{rec\_link_{dm}}$, $L_{rec\_link_{md}}$,  $L_{rec\_link_{bm}}$,  $L_{rec\_link_{mb}}$), Link Identity Loss ($L_{iden\_link_{dm}}$, $L_{iden\_link_{md}}$, $L_{iden\_link_{bm}}$, $L_{iden\_link_{mb}}$), , and Brightness Loss ($L_{brightness\_f}$, $L_{brightness\_b}$).

\subsubsection{Adversarial loss}
We apply adversarial loss~\cite{goodfellow2014generative} for mapping between domain $d$ and domain $b$. This is the standard loss used in all GAN, applied now to our chain of generators. For the generator mapping function
$G_{mb}(G_{dm}(x_d)) : d \rightarrow b$ and discriminator $D_b$, we express the adversarial loss function as:

{
\medmuskip=-2mu
\thinmuskip=-2mu
\thickmuskip=-2mu
\begin{equation}
\begin{split}
    L_{adv_b}(x_{d}, x_{b}, G_{dm}, G_{mb}, D_b)  =
    \mathbf{E}_{x_{b} \sim p_{data}}[\log (D_b(x_{b}))] \\
    + \mathbf{E}_{x_{d} \sim p_{data}}[\log (1 - D_b(G_{mb}(G_{dm}(x_d)))]
\end{split}
\end{equation}
}

\noindent where $G_{mb}(G_{dm}(x_d))$ is trying to generate images that are similar to images in domain $b$, while $D_b$ aims to distinguish between the generated images and real $x_b$. $\mathbf{E}_{x_{\cdot} \sim p_{data}}[\cdot]$ denotes the empirical losses incurred on the training data $p_{data}$ available to us. Generators try to minimize this loss function, ${arg\,\underset{{\mbox{\tiny $G_{dm},G_{mb}$}}}{min}\, \underset{\mbox{\tiny $D_b$}}{max} ~L_{adv_b}(G_{dm},G_{mb},D_b,x_d,x_b)}$, while the adversary $D_b$ aims to maximize it.

Similarly, for mapping function $G_{md}(G_{bm}(x_b)) : b \rightarrow d$ mapping from bright to dark and discriminator $D_d$, we have

$arg\,\underset{{\mbox{\tiny $G_{bm},G_{md}$}}}{min}\, \underset{\mbox{\tiny $D_d$}}{max} ~L_{adv_d}(x_d,x_b,G_{bm},G_{md},D_d)$.

\subsubsection{Reconstruction loss}
Reconstruction loss is a cycle consistency term measuring the difference between any input and its generated reconstruction. This is inspired by CycleGAN~\cite{CycleGAN2017}, but includes additional terms. We generalize cycle consistency to include link reconstruction loss necessary to support our middle stage, and chain reconstruction loss between the source and final target domains.

Link reconstruction loss measures the cycle consistency between two adjacent domains. For reconstruction $d \rightarrow m \rightarrow d$, the link reconstruction loss is defined as:
\begin{equation}
\begin{split}
    L_{rec\_link_{dm}}\left(G_{dm},G_{md},x_{d}\right) &= \\
    \mathbf{E}_{x_{d} \sim p_{data}}\bigl[\| &G_{md}(G_{dm}(x_{d})) - x_{d}\|_1\bigr]
\end{split}
\end{equation}

\noindent where we require the reconstruction $G_{md}(G_{dm}(x_{d}))$ map the input $x_d$ to itself. In ChainGAN, there are four link reconstruction losses, corresponding to:  ($d \rightarrow m \rightarrow d$),  ($m \rightarrow d \rightarrow m$), ($m \rightarrow b \rightarrow m$), ($b \rightarrow m \rightarrow b$).

Chain reconstruction loss is the cycle consistency from end-to-end between non-adjacent domains. For reconstruction ($d \rightarrow m \rightarrow b \rightarrow m \rightarrow d$), we require  $G_{md}(G_{bm}(G_{mb}(G_{dm}(x_{d}))))$ map to the input $x_d$. The other direction ($b \rightarrow m \rightarrow d \rightarrow m \rightarrow b$) has a similar requirement. The chain reconstruction loss is defined as:
\begin{equation}
\begin{split}
         L_{rec\_chain_{db}}(&G_{dm},G_{mb},G_{bm},G_{md},x_{d}) =  \\
         \mathbf{E}_{x_{d} \sim p_{data}}\bigl[\| &G_{md}(G_{bm}(G_{mb}(G_{dm}(x_{d})))) - x_{d}\|_1\bigr]
\end{split}
\end{equation}

\subsubsection{Identity loss}
Identity loss is to regularize the generator to be near an identity mapping when real samples of the \textit{target} domain are provided~\cite{Taigman2016}. We use the name link identity loss for the new terms which support our middle stage. We use the name chain identity loss for terms which measure an end-to-end loss analogous to CycleGAN, but in our model represent multistage cycles.

Link identity loss is defined for each of the four generators and its target domain. For example, for generator $G_{md}$, the link identity loss is define as:
\begin{equation}
\begin{split}
         L_{iden\_link_{md}}(G_{md}) =
         \mathbf{E}_{x_{d} \sim p_{data}}\bigl[\left\| G_{md}(x_{d}) - x_{d}\right\|_1\bigr]
\end{split}
\end{equation}
Other link losses are similarly defined for the generators $G_{dm},G_{mb},G_{bm}$.

Chain identity loss is defined for two mapping functions, $G_{mb}(G_{dm}())$ and $G_{md}(G_{bm}())$, and their target domains $b$ and $d$. For function $G_{mb}(G_{dm}())$, the chain identity loss is defined as:
\begin{equation}
\begin{split}
         &L_{iden\_chain_{db}}(G_{dm},G_{mb}) = \\
         &\mathbf{E}_{x_{b} \sim p_{data}}\bigl [\left\| G_{mb}(G_{dm}(x_{b})) - x_{b}\right\|_1\bigr]
\end{split}
\end{equation}

\subsubsection{Brightness loss}
The domain $m$ has no true images to act as a constraint during training. Thus, we introduce the concept of brightness loss, to keep the brightness of generated images in domain $m$ in a reasonable range between the brightness of domain $d$ and $b$.  The log brightness ratio of domain $m$ and domain $b$ is required to lie near a desired brightness increase value $t$, within a range of $r$, which are hyperparameters we tune experimentally.

In the forward path, the input domain is $x_{d}$, and images in domain $m$ and $b$ are generated by $G_{dm}(x_{d})$ and $G_{mb}(G_{dm}(x_{d}))$.  We define this brightness loss as:

{\small
\begin{equation}
\begin{split}
         &L_{brightness\_f} = \\
         &\max\biggl(\bigl|\mathbf{E}_{x_{d} \sim p_{data}}\left[
        \log\bigl( \frac {G_{dm}(x_{d})} {G_{mb}(G_{dm}(x_{d}))}\bigr )\right]- {r}~   \bigr|-t,\;\;0\biggr)
\end{split}
\end{equation}}

\vspace{12pt}
\noindent In the backward path, the input domain is $x_b$, and images of domain $m$ are generated by $G_{bm}(x_{b})$. We define this brightness loss as:

\begin{equation}
\begin{split}
         L_{brightness\_b} &= \\
         \max\biggl(\bigl |&\mathbf{E}_{x_{b} \sim p_{data}}\left[
        \log\bigl( \frac {G_{bm}(x_{b})} {x_{b}} \bigr)\right]-{r}~\bigr|-t,\;\;0\biggr)
\end{split}
\end{equation}

\section{Experimental Details}
\label{experiment}

\noindent \textbf{Data Sets:}
Our data set is composed of an unpaired training dataset and paired test set. In our training dataset, we included 1018 low light images and 1143 normal light images. In our testing dataset, we included 267 paired test images to enable evaluation against other methods. All images were obtained from prior work on low light image enhancement \cite{wei_deep_2018,RAISE,NEP,7782813,MEF,DICM,chen_learning_2018}.

\noindent \textbf{Parameters:}
  All parameters were set empirically.  When training generators, the weights of chain reconstruction losses, chain identity losses and brightness losses are 0.1, while others are 0.05. Link identity loss for $G_{md}$ and $G_{mb}$ are 0.0, $G_{dm}$ and $G_{bm}$ are 0.1. Brightness loss ratio was set to $t=0.4, r=0.2$.

We implement the model using the framework PyTorch \cite{paszke2017automatic}. The model is trained for 200 epochs. The initial learning rate is set as 0.04 and follows a cosine learning rate decay. We use the Adam optimizer~\cite{adam} with momentum of 0.5.

\noindent \textbf{Generator and discriminator architecture: }
ChainGAN generators consist of sequential residual blocks with identical layout, which aim to preserve features and avoiding checkerboard artifacts, inspired by the generator proposed in Super-Resolution GAN \cite{ledig2017photo}. The ChainGAN discriminators use a 70 x 70 PatchGAN\cite{Isola2017} design. The layers of the model are listed in Table \ref{tab:discriminator}. For all layers, the padding is set to 1.

{

\setlength{\tabcolsep}{2pt}
\begin{table}[h!]
\parbox{1.00\linewidth}
{
 \centering
 \begin{tabular}{||c|c|c|c|c|c||}
 \hline
 Inputs & Operator & Kernel & Channel & Stride & Outputs  \\ [0.5ex]
 \hline
 Input & CIR & $3\times3$ & 64 & 1 & block1 \\
 block1 &  CIR & $3\times3$ & 64 & 1 & block2\\
 block2 &  CIR & $3\times3$ & 64 & 1 & block3\\
 bl3+bl1 &  CIR & $3\times3$ & 64 & 1 & block4\\
 block4 &  CIR & $3\times3$ & 64 & 1 & block5\\
 bl5+bl3 &  CT & $3\times3$ & 3 & 1 & output\\[1ex]
\hline
\hline
 Inputs & Operator & Kernel & Channel & Stride & Outputs  \\ [0.5ex]
 \hline
 Input & Conv & $4\times4$ & 64 & 2 & Conv0 \\
 ~Conv0~ &  CIL & $4\times4$ & $64\times2$ & 2 & block1\\
 block1 &  CIL & $4\times4$ & $64\times4$ & 2 & block2\\
 block2 &  CIL & $4\times4$ & $64\times8$ & 2 & block3\\
 block3 & Conv & $4\times4$ & 1 & 1 & output \\[1ex]
 \hline
 \end{tabular}
}
\vspace{2pt}
 \caption[Architecture details of generators and discriminators]{(Above) Architecture details of generators. (Below) The architecture of  discriminators. $CIR$=$Conv\&Instance Normalization\&ReLU$. $CT$=$Conv\&Tanh$. \\
 $CIL$=$Conv\&Instance Normalization\&LeakyReLU$. }\label{tab:discriminator}
\vspace{-12pt}
\end{table}
}

\section{Results}
\label{result}

We compare our method both numerically and visually against the baseline methods of CycleGAN, Gamma Correction, LIME, and RetinexNet, and show that our method produces superior results.

\noindent \textbf{CycleGAN} \cite{CycleGAN2017}  is a two ways generative model for domain transfer between unpaired datasets. This method was not used for Low Light Image Enhancement, but since ChainGAN is a generalization of this method, we include CycleGAN as a baseline to show that the extension to ChainGAN is necessary.

\noindent \textbf{Gamma Correction} is not sufficient to deal with dark images due to noise, saturation, and contrast problems. However it is a useful baseline since most image editing programs have a similar enhancement control. We use $\gamma$ = 4.0.

\noindent \textbf{LIME} \cite{7782813} finds an illumination map from low light images then creates normal light images by enhancing the illumination map. It is specifically designed to enhance low light images.

\noindent \textbf{RetinexNet} \cite{wei_deep_2018}  is a supervised learning method which combines Retinex theory and deep learning. It uses a disentangled illumination and reflectance map, and is specifically designed to enhance low light images.

\vspace{4pt}\noindent To provide fair numerical and visual comparisons, we use the author provided implementations of prior methods with default settings. Since some methods output 256x256 images, and some run at higher resolution, we run all methods in their default configuration and downsample outputs to 256x256.

{

\setlength{\tabcolsep}{2pt}
\begin{table}[t]
\parbox{1.00\linewidth}{
 \centering

\begin{tabular}{l|lll}
\hline
                 & MSE         & SSIM        & PSNR        \\ \hline
RetinexNet~\cite{wei_deep_2018}       & 4309.1 & 0.464 & 12.61 \\ %
LIME~\cite{7782813}             & 3953.1 & 0.549 & 13.69 \\ %
Gamma & 5658.2 & 0.540 & 11.97 \\ %
CycleGAN~\cite{CycleGAN2017}         & 2816.5 & 0.535 & 16.08 \\ %
ChainGAN~[ours]        & \textbf{2201.2}  & \textbf{0.593} & \textbf{16.73}  \\ \hline
\end{tabular}
\vspace{2pt}
  \caption{Numerical comparison against baseline methods. ChainGAN produces better numerical results than other tested methods.}
\label{tab:generator}
 }

\end{table}
}

\begin{figure*}[h!]
\vspace{10 mm}
\makebox[\linewidth]{

\begin{tabularx}{\textwidth} {
   >{\centering\arraybackslash}X
   >{\centering\arraybackslash}X
   >{\centering\arraybackslash}X
   >{\centering\arraybackslash}X
   >{\centering\arraybackslash}X
   >{\centering\arraybackslash}X
   >{\centering\arraybackslash}X  }
  Input & ChainGAN & CycleGAN & RetinexNet & Gamma & LIME  & Target \\
\end{tabularx}
}
    \makebox[\linewidth]{
        \includegraphics[width=1\linewidth]{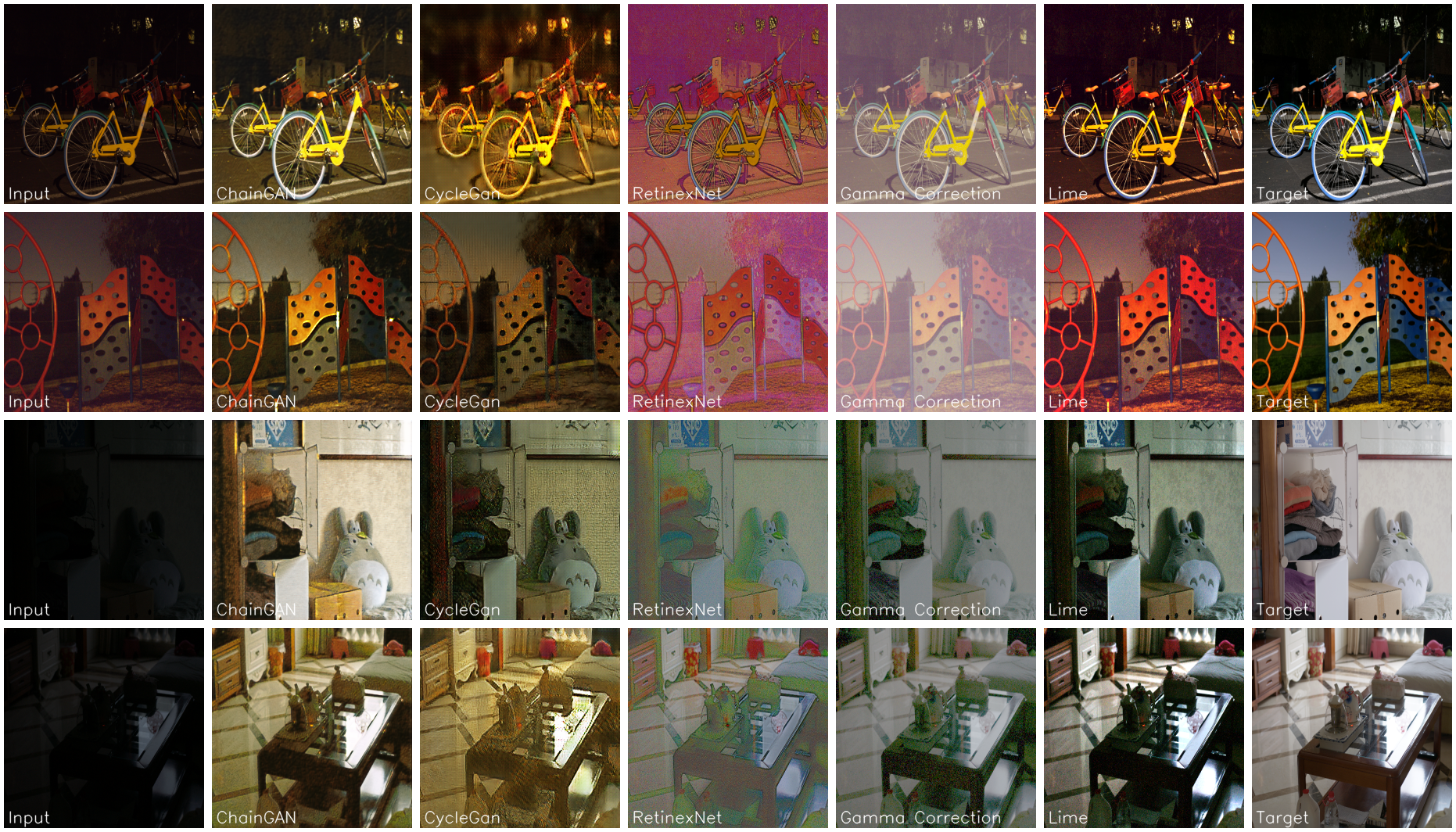}

    }
     \makebox[\linewidth]{
        \includegraphics[trim=0 265 0 1070, clip,width=1\linewidth]{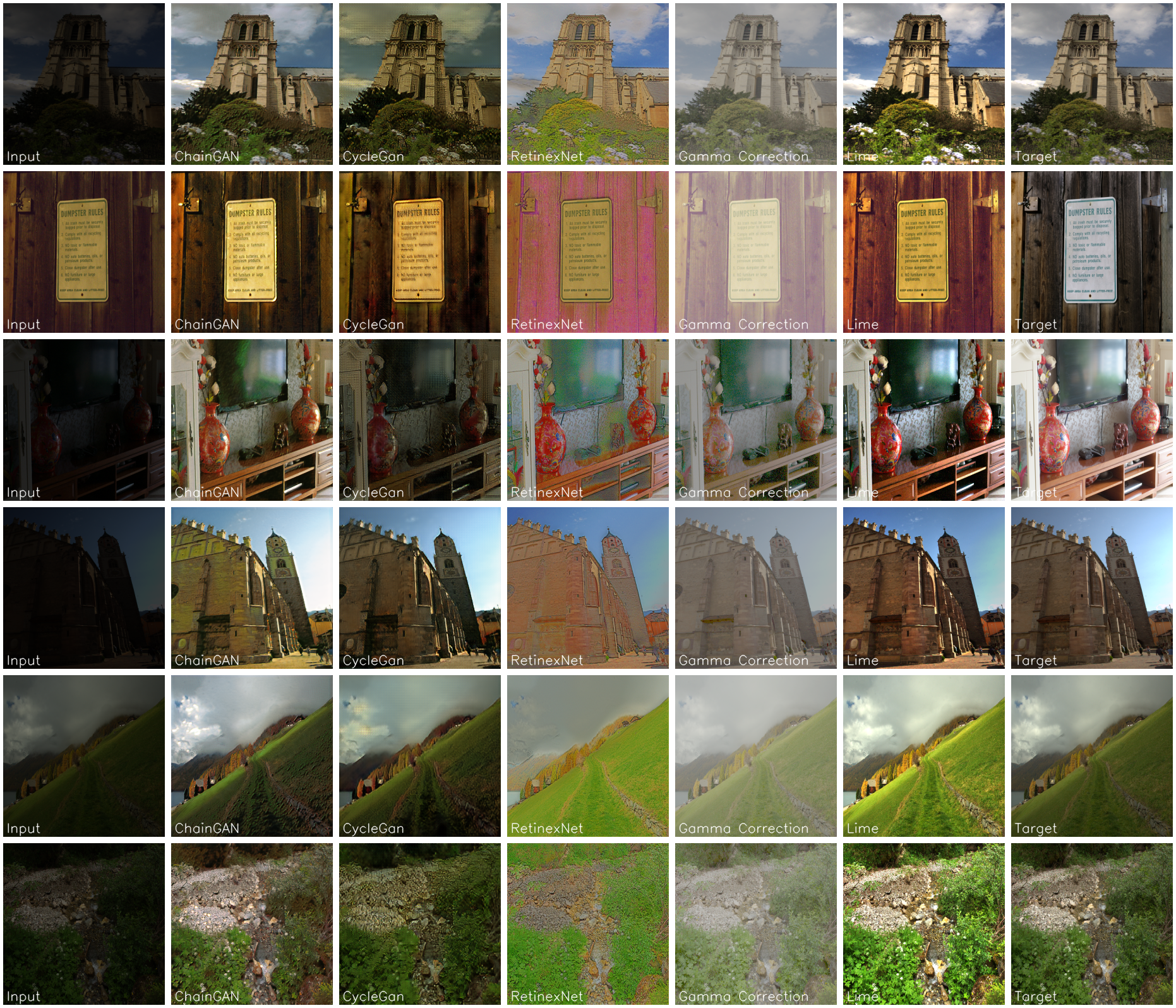}

    }
        \makebox[\linewidth]{
        \includegraphics[trim=0 0 0 1070, clip,width=1\linewidth]{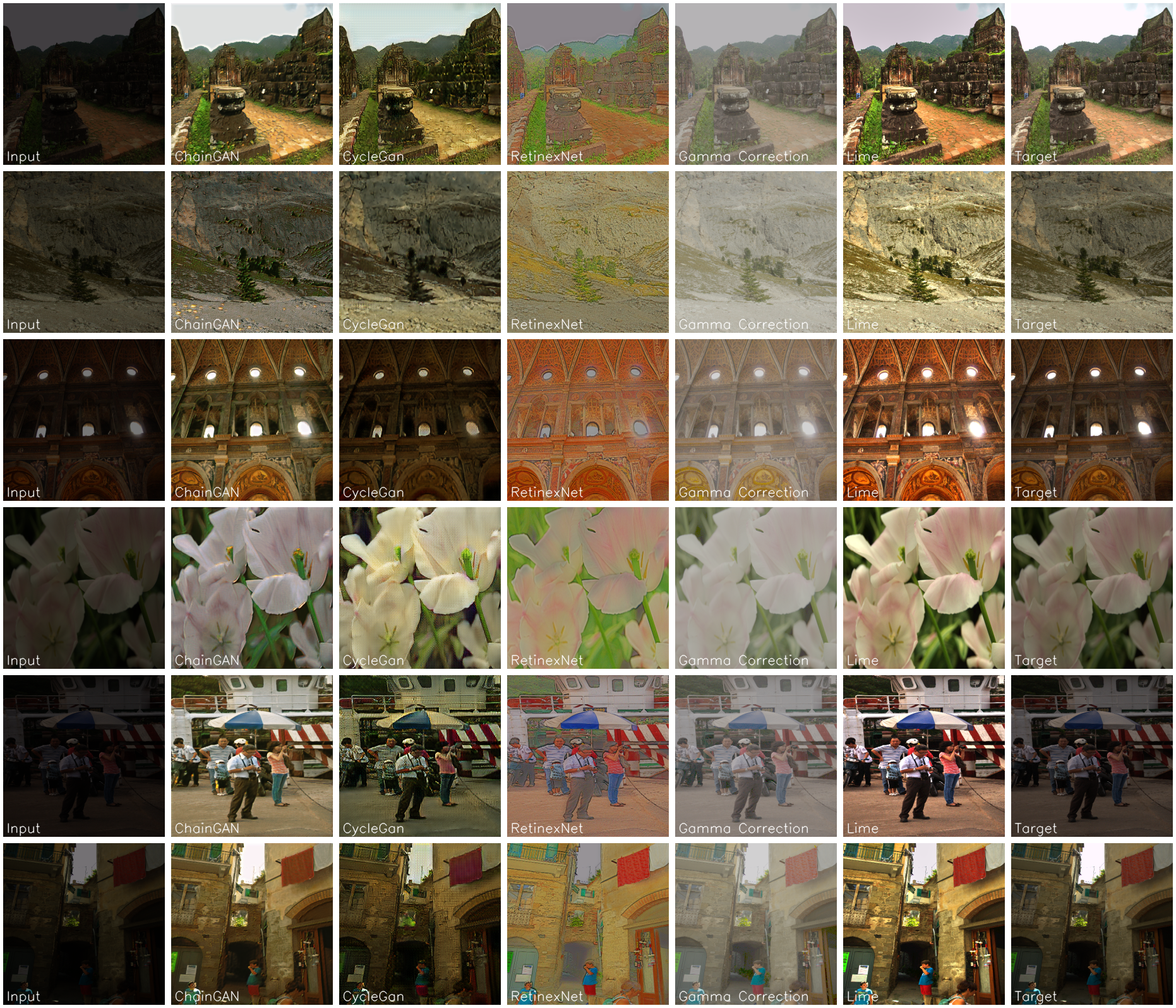}

    }
    \makebox[\linewidth]{
        \includegraphics[trim=0 795 0 535, clip,width=1\linewidth]{images/WACV_comparison_combine1.png}

    }

    \caption{Detailed comparisons of our results with other models. From left to right: input images, our results, CycleGAN, RetinexNet, gamma correction, LIME, and target normal light images.}
    \label{fig:result1}
\end{figure*}

\newcommand\FBS{6.0em}
\begin{figure*}[h]

\makebox[\linewidth]{
\begin{tabularx}{\textwidth} {
   >{\centering\arraybackslash}X
   >{\centering\arraybackslash}X
   >{\centering\arraybackslash}X
   >{\centering\arraybackslash}X
   >{\centering\arraybackslash}X  }
  CG-$MiddleStage$ & CG-$L_{bright}-L_{iden}$ & CG-$L_{iden}$ & ChainGAN (CG)  & Target \\
\end{tabularx}
}

\makebox[\linewidth]{
        \includegraphics[trim=0 0 0 275, clip,
        width=1\linewidth]{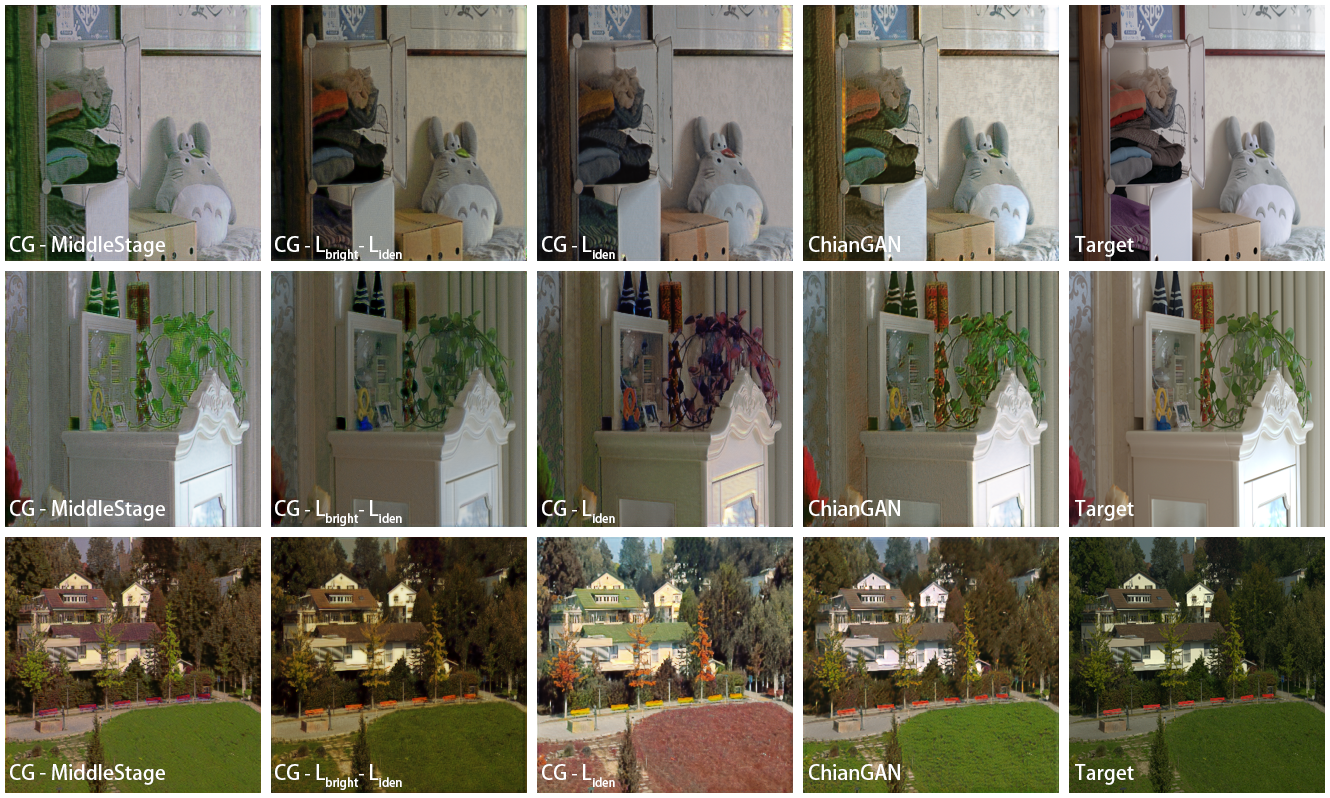}
    }
    \caption{Ablation study comparing our full ChainGAN (CG) method to ablations without a middle stage, without brightness and identity losses, and without identity loss. }
    \label{fig:ablation}
\vspace{-10pt}
\end{figure*}

{
\setlength{\tabcolsep}{1.2pt}
\begin{table}[t]
\footnotesize
\centering
\begin{tabular}{l|lllll}
        \hline   & RetinexNet & Gamma & CycleGAN & LIME & ChainGAN \\ \hline
RetinexNet~\cite{wei_deep_2018} & -          & $23\%$    & $18\%$       & $7\%$    & $15\%$ \\
Gamma      & $77\%$         & -     & $35\%$       & $30\%$   & $27\%$  \\
CycleGAN~\cite{CycleGAN2017}   & $82\%$         & $65\%$    & -        & $47\%$   & $43\%$  \\
LIME~\cite{7782813}       & $93\%$         & $70\%$    & $53\%$       & -    & $44\%$    \\
ChainGAN [ours]   & $85\%$         & $73\%$    & $57\%$       & $56\%$   & -   \\\hline
\end{tabular}
\vspace{2pt}
\caption{Preference matrix from pairwise crowdsourced human judgements.  Our proposed method produced images judged better than baseline methods in the majority of cases. }
\label{table:AMTresult}
\vspace{-12pt}
\end{table}
}

\subsection{Numerical comparison}
Numerical comparison is provided in Table \ref{tab:generator}.  We used MSE to evaluate absolute difference, structural similarity (SSIM) as an algorithmic perceptual metric~\cite{wang04}, and PSNR to evaluate noise. Since low-light image enhancement may have spatially non-uniform effect, ``ground truth'' images do not truly exist.  Our paired images allow only a relative comparison between methods, not absolute errors as would be reported for well defined problems such as denoising. We find that ChainGAN has better performance than the baseline methods we compare to.

\subsection{Visual comparison}
Visual comparison is provided in Figure \ref{fig:result1}, with additional images in the supplemental materials. Many artifacts are visible only when viewing at full resolution. ChainGAN produces the most realistic results with the best color consistency and correct brightness level when compared with the  normal light image.  CycleGAN fails to recover the overall tint correctly and the resulting image has noise. RetinexNet fails to produce consistent color and keep image details. Gamma correction is washed out and shows significant noise in the image.
LIME generates images with high saturation, which often look overly vibrant.

\subsection{Human preference}
  No computational measure can fully replace human perception and individual viewers will prefer different images, thus human preference tests were performed across multiple viewers. We made pairwise comparisons between all methods, asking users for a forced choice judgement of which image more closely matched the target. A total of $750$ comparisons were made, using $15$ randomly sampled images, with each pair evaluated by 5 users on Amazon Mechanical Turk (AMT). Table \ref{table:AMTresult} is the resulting preference matrix, showing that on average users preferred the images generated by our ChainGAN model to those generated by other methods.

{

\setlength{\tabcolsep}{2pt}
\begin{table}[t]
\parbox{1.00\linewidth}{
 \centering
\begin{tabular}{l|lll}
\hline
                         & MSE         & SSIM        &         \\ \hline
CG-$MiddleStage$                 & 2235.7 & 0.581 & \\
CG-$L_{brightness}$-$L_{iden}$               & 2839.5  & 0.581 &  \\
CG-$L_{iden}$        & 3223.2 & 0.558  &  \\
ChainGAN (CG) & \textbf{2201.2} & \textbf{0.593} &  \\ \hline

\end{tabular}
\vspace{2pt}
 \caption{ Ablation study numerical comparison. Our full ChainGAN (CG) model outperforms variations without the middle stage or with losses removed.
 }
\label{tab:ablation}
}
\vspace{-10pt}
\end{table}
}

{

\setlength{\tabcolsep}{2pt}
\begin{table}[t]
\footnotesize
\parbox{1.00\linewidth}{
 \centering

\begin{tabular}{cc|ccccc}
\hline
       &      & RetinexNet  & LIME   & Gamma   &CycleGAN  &ChainGAN  \\ \hline
 low      &    &3233.0	&3179.3	&3157.6	&3131.7	&\textbf{2480.6} \\ %
middle       &    &4327.6	&3386.5	&3237.7	&2553.6	&\textbf{1722.8} \\ %
high       &    &5366.7	&5299.3	&2756.7	&2764.3	&\textbf{2400.3} \\ \hline
\end{tabular}
  \vspace{2pt}
  \caption{Comparison of Mean Squared Error (MSE) against baseline methods when spliting test data by brightness. ChainGAN produces better results at all brightness levels.}
\label{tab:groups}
 }
\vspace{-10mm}
\end{table}
}

\section{Ablation and brightness sensitivity}
The ChainGAN method introduces a chain with more than one link of cycle consistent GANs. We believe this architecture allows the model to take two small steps rather than one large step between the two endpoint domains. We investigate this hypothesis by comparing the model with and without the \textit{middle stage}. In addition, we considered removal of \textit{brightness} and \textit{identify} loss terms.  Figure \ref{fig:ablation} shows resulting images and  Table \ref{tab:ablation} shows resulting error measures.

\noindent \textit{Middle stage removed: } Removing the middle stage reduces our model to one very similar to CycleGAN~\cite{CycleGAN2017}. In the results section we used the exact architecture and hyper-parameters from the prior work in order to represent it fairly. In this study we use the exact architecture of ChainGAN, with only one link instead of two, in order to provide as close a comparison of the effect of architecture change as possible.

With the middle stage removed, in visual comparison the model sometimes suffers from generating images with inconsistent color, e.g. There is excessive green tint on the curio shelf next to the plant.

Numeric error measures support that our full ChainGAN model performs  better than the reduced model. To validate perceptual quality, we again performed a forced choice human judgement experiment using AMT. Using the same method as presented in the results section, on a trial with 75 judgements of 15 randomly selected pairs, the full model was found to more closely match the target image, 41 to 34. Thus, the human observers agreed with our observation that the middle stage is helpful to produce consistent results.

\vspace{.2em}
\noindent \textit{Brightness and identity loss removed}: In order to demonstrate that $L_{brightness}$ and $L_{iden}$ are important, we compared to these two terms removed. Numerical error measures confirm that including these terms produces superior results. From empirical observation, we believe that $L_{brightness}$ in particular helps the model to boost images to the ideal brightness level, while preserving details and color. Without it ChainGAN will generate darker images than expected.

We considered the possibility that brightness loss alone could serve the same function as identity loss $L_{iden}$.  We generated comparisons with $L_{brightness}$, but without $L_{iden}$. We found that the overall color tint is changed, e.g. notice that the plants have an incorrect red cast. Numeric error measures confirm that removing $L_{iden}$ produces inferior results.

\vspace{.2em}
\noindent \textit{Brightness sensitivity}:
Results may be dependant on the brightness of the input images. Perhaps very dark images are better enhanced by one method, while those which are only a little too dark are better enhanced by some other method. In order to investigate this possibility we segmented our test dataset into three brightness groups (low, middle, high). These groups were created by simply sorting test images by their average brightness, and assigning 1/3 of the images to each group. Table \ref{tab:groups} shows that our method produces better results at all brightness levels.

\section{Conclusion}
\label{conclusion}

We propose a method for the important problem of low-light image enhancement, and provide experimental results showing that it compares favorably to the state of the art. This method uses unpaired images for training which relieves the need for large amounts of supervised training data.

To introduce the Chain architecture, our proposed methods requires additional generators to vanilla CycleGAN, which requires longer training time on our GTX 1080ti machine.

\IEEEpeerreviewmaketitle


\newpage
{\small
\begin{thebibliography}{10}
\providecommand{\url}[1]{{#1}}
\providecommand{\urlprefix}{URL }
\expandafter\ifx\csname urlstyle\endcsname\relax
  \providecommand{\doi}[1]{DOI~\discretionary{}{}{}#1}\else
  \providecommand{\doi}{DOI~\discretionary{}{}{}\begingroup
  \urlstyle{rm}\Url}\fi

\bibitem{agostinelli2013adaptive}
Agostinelli, F., Anderson, M.R., Lee, H.: {Adaptive Multi-Column Deep Neural
  Networks with Application to Robust Image Denoising}.
\newblock In: C.J.C. Burges, L.~Bottou, M.~Welling, Z.~Ghahramani, K.Q.
  Weinberger (eds.) Advances in Neural Information Processing Systems 26, pp.
  1493--1501. Curran Associates, Inc. (2013)

\bibitem{buades2005non}
Buades, A., Coll, B., Morel, J.M.: A {N}on-local {A}lgorithm for {I}mage
  {D}enoising.
\newblock In: 2005 IEEE Computer Society Conference on Computer Vision and
  Pattern Recognition (CVPR'05), vol.~2, pp. 60--65. IEEE (2005)

\bibitem{chatterjee2011patch}
{Chatterjee}, P., {Milanfar}, P.: {Patch-Based Near-Optimal Image Denoising}.
\newblock IEEE Transactions on Image Processing \textbf{21}(4), 1635--1649
  (2012)

\bibitem{chen_learning_2018}
Chen, C., Chen, Q., Xu, J., Koltun, V.: Learning to {See} in the {Dark}.
\newblock In: Proceedings of the IEEE Conference on Computer Vision and Pattern
  Recognition, pp. 3291--3300 (2018)

\bibitem{Chen:2018:DPE}
{Chen}, Y., {Wang}, Y., {Kao}, M., {Chuang}, Y.: {Deep Photo Enhancer: Unpaired
  Learning for Image Enhancement from Photographs with GANs}.
\newblock In: 2018 IEEE/CVF Conference on Computer Vision and Pattern
  Recognition, pp. 6306--6314 (2018)

\bibitem{4271520}
{Dabov}, K., {Foi}, A., {Katkovnik}, V., {Egiazarian}, K.: Image {D}enoising by
  {S}parse 3-{D} {Transform-Domain Collaborative Filtering}.
\newblock IEEE Transactions on Image Processing \textbf{16}(8), 2080--2095
  (2007).
\newblock \doi{10.1109/TIP.2007.901238}

\bibitem{RAISE}
Dang-Nguyen, D.T., Pasquini, C., Conotter, V., Boato, G.: {RAISE: A Raw Images
  Dataset for Digital Image Forensics}.
\newblock In: Proceedings of the 6th ACM Multimedia Systems Conference, MMSys
  ’15, p. 219–224. Association for Computing Machinery, New York, NY, USA
  (2015).
\newblock \doi{10.1145/2713168.2713194}

\bibitem{engin2018cycle}
{Engin}, D., {Genc}, A., {Ekenel}, H.K.: {Cycle-Dehaze: Enhanced CycleGAN for
  Single Image Dehazing}.
\newblock In: 2018 IEEE/CVF Conference on Computer Vision and Pattern
  Recognition Workshops (CVPRW), pp. 938--9388 (2018)

\bibitem{Fergus06}
Fergus, R., Singh, B., Hertzmann, A., Roweis, S.T., Freeman, W.T.: {Removing
  Camera Shake from a Single Photograph}.
\newblock In: ACM SIGGRAPH, p. 787–794. Association for Computing Machinery,
  New York, NY, USA (2006).
\newblock \doi{10.1145/1179352.1141956}

\bibitem{goodfellow2014generative}
Goodfellow, I., Pouget-Abadie, J., Mirza, M., Xu, B., Warde-Farley, D., Ozair,
  S., Courville, A., Bengio, Y.: {Generative Adversarial Nets}.
\newblock In: Advances in Neural Information Processing Systems, pp. 2672--2680
  (2014)

\bibitem{7782813}
{Guo}, X., {Li}, Y., {Ling}, H.: {LIME}: {Low-Light Image Enhancement via
  Illumination Map Estimation}.
\newblock IEEE Transactions on Image Processing \textbf{26}(2), 982--993
  (2017).
\newblock \doi{10.1109/TIP.2016.2639450}

\bibitem{Hasinoff16}
Hasinoff, S.W., Sharlet, D., Geiss, R., Adams, A., Barron, J.T., Kainz, F.,
  Chen, J., Levoy, M.: {Burst Photography for High Dynamic Range and Low-Light
  Imaging on Mobile Cameras}.
\newblock ACM Trans. Graph. \textbf{35}(6) (2016).
\newblock \doi{10.1145/2980179.2980254}

\bibitem{Isola2017}
{Isola}, P., {Zhu}, J., {Zhou}, T., {Efros}, A.A.: {Image-to-Image Translation
  with Conditional Adversarial Networks}.
\newblock In: 2017 IEEE Conference on Computer Vision and Pattern Recognition
  (CVPR), pp. 5967--5976 (2017)

\bibitem{adam}
Kingma, D.P., Ba, J.: Adam: {A} {M}ethod for {S}tochastic {Optimization}.
\newblock In: Y.~Bengio, Y.~LeCun (eds.) 3rd International Conference on
  Learning Representations, {ICLR} 2015, San Diego, CA, USA, May 7-9, 2015,
  Conference Track Proceedings (2015)

\bibitem{land1977retinex}
Land, E.H.: The {Retinex} {Theory} of {Color} {Vision}.
\newblock Scientific American \textbf{237}(6), 108--129 (1977)

\bibitem{ledig2017photo}
{Ledig}, C., {Theis}, L., {Huszár}, F., {Caballero}, J., {Cunningham}, A.,
  {Acosta}, A., {Aitken}, A., {Tejani}, A., {Totz}, J., {Wang}, Z., {Shi}, W.:
  {Photo-Realistic Single Image Super-Resolution Using a Generative Adversarial
  Network}.
\newblock In: 2017 IEEE Conference on Computer Vision and Pattern Recognition
  (CVPR), pp. 105--114 (2017)

\bibitem{DICM}
{Lee}, C., {Lee}, C., {Kim}, C.: Contrast {Enhancement} {Based} on {Layered}
  {Difference} {Representation}.
\newblock In: 2012 19th IEEE International Conference on Image Processing, pp.
  965--968 (2012)

\bibitem{lefkimmiatis2018universal}
{Lefkimmiatis}, S.: {Universal Denoising Networks : A Novel CNN Architecture
  for Image Denoising}.
\newblock In: 2018 IEEE/CVF Conference on Computer Vision and Pattern
  Recognition, pp. 3204--3213 (2018)

\bibitem{Liu2014}
Liu, Z., Yuan, L., Tang, X., Uyttendaele, M., Sun, J.: Fast {Burst} {Images}
  {Denoising}.
\newblock ACM Transactions on Graphics (TOG) \textbf{33}(6) (2014)

\bibitem{lore2017llnet}
Lore, K.G., Akintayo, A., Sarkar, S.: {LL}-{N}et: A {Deep} {Autoencoder}
  {Approach} to {Natural} {Low-light} {Image} enhancement.
\newblock Pattern Recognition \textbf{61}(C), 650--662 (2017)

\bibitem{MEF}
{Ma}, K., {Zeng}, K., {Wang}, Z.: Perceptual {Quality} {Assessment} for
  {Multi-Exposure} {Image} {Fusion}.
\newblock IEEE Transactions on Image Processing \textbf{24}(11), 3345--3356
  (2015)

\bibitem{motwani2004survey}
Motwani, M.C., Gadiya, M.C., Motwani, R.C., Harris, F.C.: Survey of {Image}
  {Denoising} {Techniques}.
\newblock In: Proceedings of GSPX, pp. 27--30 (2004)

\bibitem{Nara_enhancing}
{Narasimhan}, S.G., {Nayar}, S.K.: Enhancing {Resolution} along {Multiple}
  {Imaging} {Dimensions} {Using} {Assorted} {Pixels}.
\newblock IEEE Transactions on Pattern Analysis and Machine Intelligence
  \textbf{27}(4), 518--530 (2005).
\newblock \doi{10.1109/TPAMI.2005.76}

\bibitem{pan2016blind}
{Pan}, J., {Sun}, D., {Pfister}, H., {Yang}, M.: {Blind Image Deblurring Using
  Dark Channel Prior}.
\newblock In: 2016 IEEE Conference on Computer Vision and Pattern Recognition
  (CVPR), pp. 1628--1636 (2016)

\bibitem{paszke2017automatic}
Paszke, A., Gross, S., Chintala, S., Chanan, G., Yang, E., DeVito, Z., Lin, Z.,
  Desmaison, A., Antiga, L., Lerer, A.: Automatic {Differentiation} in
  {P}y{T}orch  (2017)

\bibitem{Taigman2016}
Taigman, Y., Polyak, A., Wolf, L.: Unsupervised {Cross-Domain} {Image}
  {Generation}.
\newblock In: 5th International Conference on Learning Representations, {ICLR}
  2017, Toulon, France, April 24-26, 2017, Conference Track Proceedings.
  OpenReview.net (2017)

\bibitem{Tellen07}
Telleen, J., Sullivan, A., Yee, J., Wang, O., Gunawardane, P., Collins, I.,
  Davis, J.: {Synthetic} {Shutter} {Speed} {Imaging}.
\newblock Computer Graphics Forum  (2007).
\newblock \doi{10.1111/j.1467-8659.2007.01082.x}

\bibitem{710815}
{Tomasi}, C., {Manduchi}, R.: Bilateral {Filtering} for {Gray} and {Color}
  {Images}.
\newblock In: Sixth International Conference on Computer Vision (IEEE Cat.
  No.98CH36271), pp. 839--846 (1998).
\newblock \doi{10.1109/ICCV.1998.710815}

\bibitem{wang2011new}
Wang, J., Zhang, C., Hao, P.: {New Color Filter Arrays of High Light
  Sensitivity and High Demosaicking Performance}.
\newblock In: 2011 18th IEEE International Conference on Image Processing, pp.
  3153--3156. IEEE (2011)

\bibitem{NEP}
Wang, S., Zheng, J., Hu, H.M., Li, B.: {Naturalness Preserved Enhancement
  Algorithm for Non-Uniform Illumination Images}.
\newblock IEEE Transactions on Image Processing : a publication of the IEEE
  Signal Processing Society \textbf{22} (2013).
\newblock \doi{10.1109/TIP.2013.2261309}

\bibitem{wei_deep_2018}
Wei, C., Wang, W., Yang, W., Liu, J.: {Deep Retinex Decomposition for Low-Light
  Enhancement}.
\newblock In: British Machine Vision Conference (2018)

\bibitem{zhang2017beyond}
{Zhang}, K., {Zuo}, W., {Chen}, Y., {Meng}, D., {Zhang}, L.: {Beyond a Gaussian
  Denoiser: Residual Learning of Deep CNN for Image Denoising}.
\newblock IEEE Transactions on Image Processing \textbf{26}(7), 3142--3155
  (2017)

\bibitem{wang04}
{Zhou Wang}, {Bovik}, A.C., {Sheikh}, H.R., {Simoncelli}, E.P.: {Image Quality
  Assessment: From Error Visibility to Structural Similarity}.
\newblock IEEE Transactions on Image Processing \textbf{13}(4), 600--612 (2004)

\bibitem{CycleGAN2017}
{Zhu}, J., {Park}, T., {Isola}, P., {Efros}, A.A.: {Unpaired Image-to-Image
  Translation Using Cycle-Consistent Adversarial Networks}.
\newblock In: 2017 IEEE International Conference on Computer Vision (ICCV), pp.
  2242--2251 (2017)

\end{thebibliography}

}
\end{document}